\documentclass[lettersize,journal]{IEEEtran}
\usepackage{amsmath,amsfonts}
\usepackage{algorithmic}
\usepackage{algorithm}
\usepackage{array}
\usepackage[caption=false,font=normalsize,labelfont=sf,textfont=sf]{subfig}
\usepackage{textcomp}
\usepackage{stfloats}
\usepackage{url}
\usepackage{verbatim}
\usepackage{graphicx}
\usepackage{colortbl}
\usepackage{cite}
\usepackage{multirow}
\usepackage{tabularx,booktabs}
\usepackage{hyperref}
\usepackage{fontawesome}
\usepackage{bm}
\usepackage{graphicx}
\usepackage{multirow}
\usepackage{booktabs}
\usepackage{soul}
\usepackage{multirow}
\usepackage[table,xcdraw]{xcolor}

\soulregister\ref7
\soulregister\cite7 

\usepackage{color}

\begin{document}

\title{Collaborative Token Reduction with Reconstruction Distillation for Vision Transformer
}
\author{Sunqi Lin\textsuperscript{*}, Dacong Wang\textsuperscript{*}, Di Li\textsuperscript{\faEnvelope}, Chong Wang\textsuperscript{\faEnvelope}, ~\IEEEmembership{Member,~IEEE}, Jiazhen Xu, Bolin Zhang, Jiangbo Qian
\thanks{
Manuscript received ** **. This work was supported by the Zhejiang Provincial Natural Science Foundation (LMS26F030012), National Natural Science Foundation of China (No. 62271274), Ningbo S\&T Project (No. 2024Z004) and Ningbo Major Research and Development Plan Project (No. 2023Z225).

S. Lin, D. Wang, D. Li, C. Wang, J. Xu, B. Zhang, J. Qian are with the Faculty of Electrical Engineering and Computer
Science, Ningbo University, Ningbo 315000, China. E-mail:
\href{mailto:sunqi1209@gmail.com}{sunqi1209@gmail.com};
\href{mailto:2511100086@nbu.edu.cn}
{2511100086@nbu.edu.cn}; 
\href{mailto:lidi1@nbu.edu.cn}
{lidi1@nbu.edu.cn}; \href{mailto:wangchong@nbu.edu.cn}{wangchong@nbu.edu.cn};
\href{mailto:2311100314@nbu.edu.cn}{2311100314@nbu.edu.cn};
\href{mailto:zhangbolin@nbu.edu.cn}{zhangbolin@nbu.edu.cn};
\href{mailto:qianjiangbo@nbu.edu.cn}{qianjiangbo@nbu.edu.cn}.

\faEnvelope \ Corresponding Author: Di Li and Chong Wang.
\textsuperscript{*} \ Author contributed equally to this work: Sunqi Lin, Dacong Wang.}
}

\markboth{Lin \MakeLowercase{\textit{et al.}} 
Collaborative Token Reduction with Reconstruction Distillation for Vision Transformer
}%
{Shell \MakeLowercase{\textit{et al.}}: A Sample Article Using IEEEtran.cls for IEEE Journals}


\maketitle
\begin{abstract}

Vision Transformers (ViTs) have achieved remarkable success across a wide range of vision tasks. However, the quadratic computational complexity of self-attention with respect to the token number significantly limits their deployment in resource-constrained or real-time scenarios. Recent studies alleviate this issue through token reduction, primarily via token pruning or token merging. Pruning reduces computation by discarding low-importance tokens but may lose useful information, whereas merging preserves information by aggregating similar tokens yet cannot effectively remove irrelevant ones. Existing methods attempt to combine these strategies, but their coordination is often coarse or static, leaving fine-grained and adaptive collaboration largely unexplored.
To address this limitation, we propose Collaborative Token Reduction with Reconstruction Distillation (CTR\textsuperscript{2}D), a unified framework that jointly exploits token pruning and token merging to minimize information loss during compression. Specifically, our method adaptively coordinates merging and pruning operations based on the representation complexity of intermediate features, enabling the effective removal of both redundant and low-importance tokens. Furthermore, we introduce a reconstruction-based knowledge distillation scheme, where the uncompressed model serves as the teacher to guide the compressed model. By jointly applying label distillation and feature reconstruction distillation, the proposed framework restores incomplete representations and preserves representational consistency between the compressed and full models. Extensive experiments on the ImageNet-1K benchmark demonstrate that our approach achieves substantial computational acceleration while incurring only minimal performance degradation, outperforming existing token reduction methods.
\end{abstract}

\begin{IEEEkeywords}
Model Compression, Token Reduction, Vision Transformers, Efficient Inference Model.
\end{IEEEkeywords}

\begin{figure}[!t]
	\centering
	\includegraphics[width=3.5in]{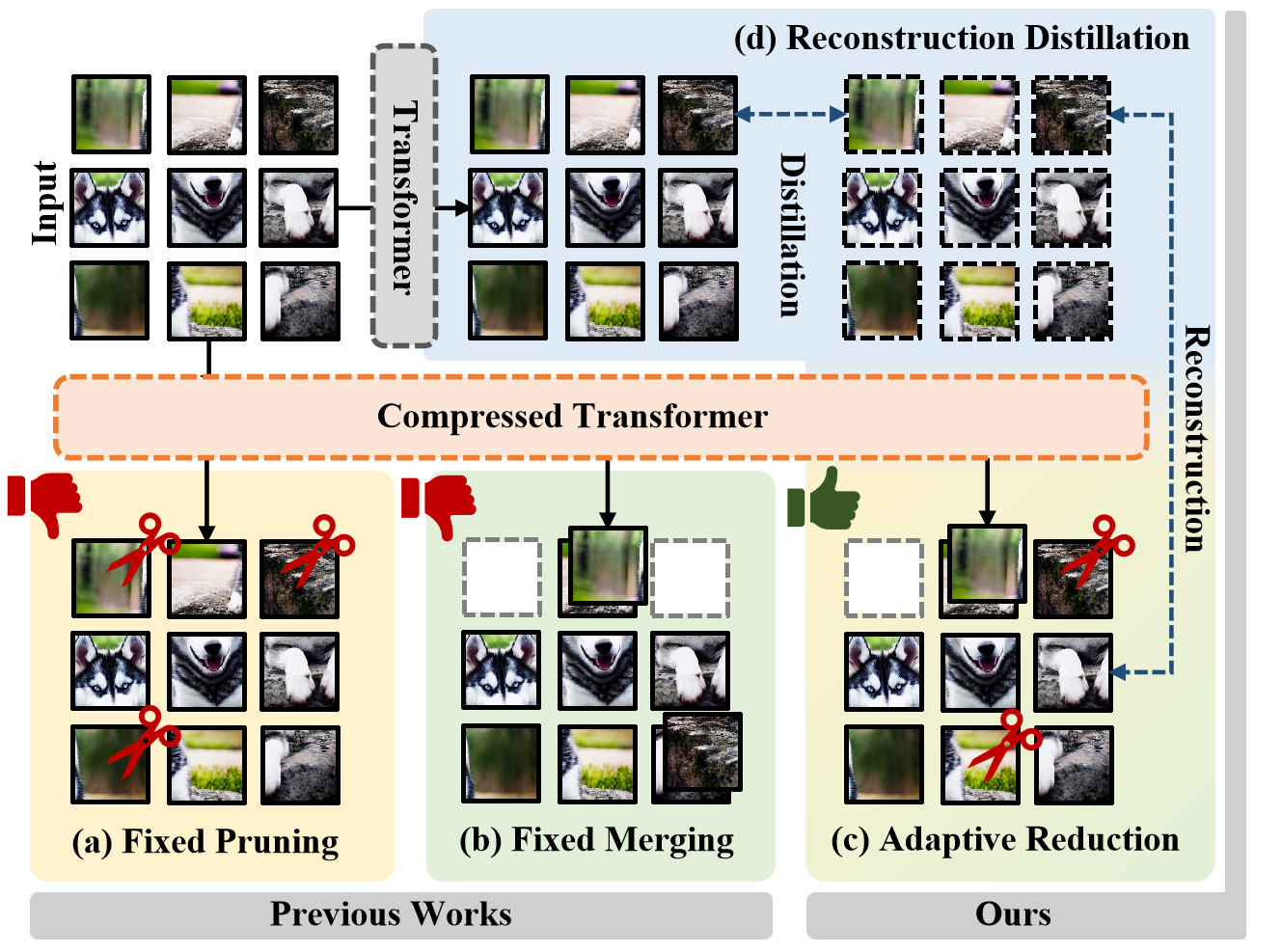}
	\caption{\textbf{Comparison of token reduction paradigms.}
(a) and (b) represent classic token pruning and merging strategies with a fixed reduction budget. (c) illustrates our Collaborative Token Reduction with Reconstruction Distillation (CTR\textsuperscript{2}D) approach, which adaptively integrates pruning and merging based on feature complexity and simultaneously distills informative knowledge from the uncompressed teacher model.
    }
	\label{fig:motivation}
\end{figure}

\section{Introduction}
\IEEEPARstart{R}{ecently}, Transformer-based architectures have demonstrated remarkable performance across a wide range of vision tasks, including image classification\cite{resnet,vgg,wrn,densenet,opam,sco-dcnn,zheng2024RSDrestructuring,lin2024RCDdistill}, object detection \cite{dai2023icme,mao2020tcs,liu2024revisitingdetection,chen2025enhancingOVD} and semantic segmentation \cite{u-net,mask-rcnn,strudel2021segmenter}. By replacing convolutional operations with self-attention, Vision Transformers (ViTs) are capable of modeling long-range dependencies through global interactions among tokens. Compared to convolutional neural networks, ViTs rely on fewer handcrafted inductive biases and thus offer greater representational flexibility, which has contributed to their strong empirical performance.

Despite these advantages, the self-attention mechanism incurs substantial computational and memory overhead, as its complexity scales quadratically with respect to the number of input tokens. This limitation poses a significant challenge for deploying ViTs in resource-constrained or latency-sensitive scenarios. As a result, reducing the number of tokens processed by the transformer has emerged as a natural and effective strategy for improving computational efficiency. However, aggressive token reduction inevitably leads to information loss, which can severely degrade the performance of the accelerated model.



To mitigate the information loss caused by token reduction, prior works\cite{rao2021dynamicvit,liang2022evit,bolya2022tome} have identified two prevalent forms of token redundancy: tokens that contribute little to the final prediction and tokens that convey highly overlapping information. Accordingly, existing methods primarily adopt token pruning or token merging strategies. Token pruning removes low-importance tokens based on importance estimation, while token merging aggregates similar tokens to reduce redundancy. Although both strategies can effectively reduce computational cost, each exhibits inherent limitations: pruning may incur irreversible information loss due to erroneous token removal, whereas merging is less effective at eliminating low-importance tokens that continue to consume computation without contributing proportionally to representation quality.

The complementary nature of token pruning\cite{pan2021IARED,rao2021dynamicvit,wang2024zeroTprune} and token merging\cite{marin2021pooling,bolya2022tome,lee2024learningDTEM} suggests that neither strategy alone  is sufficient to address all forms of token redundancy. Pruning is effective at removing low-importance tokens, whereas merging excels at reducing redundancy among highly correlated tokens. This observation motivates a collaborative token reduction paradigm that integrates both strategies within a unified framework.

In practice, most existing token reduction methods operate under a fixed token budget at each transformer layer, implicitly assuming a static reduction strategy. However, the distribution of token redundancy varies across layers and input samples, as the semantic richness and correlation of token representations evolve throughout the network. Consequently, determining how many tokens should be pruned or merged based on the current representation characteristics becomes a critical factor for achieving more efficient and information-preserving token reduction.


In this paper, we propose Collaborative Token Reduction with Reconstruction Distillation (CTR\textsuperscript{2}D), a unified framework that integrates token pruning and token merging in an adaptive manner. Motivated by the complementary nature of these two strategies, our approach models the bipartite correlations among tokens at each transformer layer to jointly capture token similarity and representational contribution. Based on this correlation analysis, the framework adaptively determines which tokens should be merged to eliminate redundant information and which tokens should be pruned to remove low-importance representations, enabling more information-preserving token reduction under a fixed computational budget.
Moreover, since token reduction inevitably results in incomplete intermediate representations, structural compression alone may lead to performance degradation. To address this issue, we further introduce a reconstruction-based self-distillation mechanism using the uncompressed model as a teacher. By leveraging both label-level supervision and feature-level reconstruction guidance, the proposed self-distillation module explicitly enforces representation consistency between the reduced and full models, thereby enhancing the quality of token representations after reduction.

\IEEEpubidadjcol

Our contributions are summarized as follows:
\begin{itemize}
\item We propose a collaborative token reduction framework that unifies token pruning and token merging within a single adaptive paradigm. By leveraging layer-wise token correlations, the framework dynamically determines which tokens should be pruned and which should be merged, enabling more effective redundancy removal while preserving critical semantic information.
\item We develop a correlation-aware reduction policy that adaptively allocates pruning and merging operations under a fixed token budget at each layer. By explicitly modeling token relationships, the proposed strategy adjusts the reduction behavior according to the evolving feature representations across transformer layers.
\item We introduce a reconstruction self-distillation mechanism that utilizes both label-level and feature-level supervision from an uncompressed teacher model. This design compensates for the representation loss caused by token reduction and significantly improves the accuracy–efficiency trade-off of compressed vision transformers.
\end{itemize}

\section{\textcolor{black}{Related Works}}\label{related works}

\subsection{Vision Transformers}

The Transformer architecture first achieved remarkable success in natural language processing (NLP) and has recently demonstrated strong performance in computer vision tasks.
ViT~\cite{dosovitskiy2020image} is the pioneering work that applies a pure transformer architecture to vision tasks without relying on convolutional operations. However, the strong performance of ViT compared with traditional CNNs typically relies on large-scale datasets for pre-training and substantial computational resources during inference. DeiT~\cite{touvron2021Deit} later enables more efficient training using only the ImageNet dataset through a set of training strategies and the introduction of a distillation token that receives supervision from a teacher network. LV-ViT~\cite{jiang2021LVVIT} further improves ViT by incorporating local information within each patch via a new training objective known as token labeling. Swin Transformer~\cite{liu2021swintransformer} introduces the ``window partition'' and ``shifted window'' mechanisms to incorporate local attention inductive bias, enabling efficient hierarchical feature extraction. EfficientViT~\cite{cai2023efficientvit} improves transformer efficiency through lightweight attention design and architectural optimization. TDRL~\cite{tan2024boostingTDRL} adopts a re-parameterization strategy that expands the model during training to enhance representation capacity and merges the auxiliary branch during inference to maintain the original model complexity.

Although vision transformers and their subsequent variants have achieved remarkable performance and demonstrated strong potential compared with earlier architectures, they still face significant computational challenges due to the quadratic complexity of the self-attention mechanism with respect to the input token number. Given the critical role of token quantity in transformer computation, token reduction has emerged as an effective paradigm for accelerating ViTs. By removing redundant tokens, such methods can significantly reduce computational overhead while preserving essential semantic information.

\subsection{Token Reduction}

Token reduction has emerged as a promising paradigm for accelerating vision transformers, and it can be broadly categorized into two streams: token pruning and token merging.
Token pruning seeks to retain tokens that are most critical to the model's decision-making while permanently removing less informative tokens, thereby reducing the token count during inference. DynamicViT~\cite{rao2021dynamicvit} introduces a lightweight token informativeness predictor that generates a binary mask for removing uninformative tokens, enabling end-to-end training via the Gumbel-softmax method. IA-RED\textsuperscript{2}~\cite{pan2021IARED} employs a learned token selector to drop less important visual tokens. EViT~\cite{liang2022evit} and Evo-ViT~\cite{xu2022evovit} further demonstrate that the attention between the CLS token and other tokens can serve as an effective measure of token importance without requiring additional trainable modules.
However, fully pruning tokens may discard useful information, making complete removal sub-optimal. Token merging addresses this by fusing similar tokens, reducing the token count while preserving information diversity. EViT~\cite{liang2022evit} reintegrates pruned tokens into independent representations. Token Pooling~\cite{marin2021pooling}, based on K-Means clustering, identifies and pools redundant tokens. ToMe~\cite{bolya2022tome} gradually merges tokens using a Bipartite Soft Matching (BSM) algorithm. Vote\&Mix~\cite{peng2024votemix} extends merging to the query dimension, achieving improved off-the-shelf performance. FATR~\cite{lee2025frequencyawaretokenreductionefficient} preserves high-frequency tokens while aggregating low-frequency tokens into compact DC tokens for frequency-aware reduction. TF-ATM~\cite{zhang2025tfatm} exploits intrinsic image properties to perform training-free, adaptive token merging based on frequency-domain patch redundancy. ATM~\cite{lee2025losslesstokenmergingfinetuning} proposes a threshold-based adaptive strategy that dynamically adjusts merging quantity across layers and input instances.

Recently, efforts have been made to combine the advantages of token pruning and merging to achieve more efficient information retention. PPT~\cite{wu2023ppt} applies pruning or merging in compressed blocks according to token score variance, but fine-grained combinations remain underexplored. Diffrate~\cite{chen2023diffrate} leverages network architecture search (NAS)~\cite{caiproxylessnas}, treating per-layer pruning and merging rates as optimization targets to find optimal compression assignments. PMViT~\cite{mao2025pruneandmergePMViT} introduces a unified token compression framework combining pruning and merging, computing token importance via a gradient-weighted attention mechanism while preserving spatial information through shortcut tokens. While these approaches avoid adding extra trainable modules, they often require additional training or complex pre-training stages, limiting their generality.
In contrast, our method enables adaptive and fine-grained integration of pruning and merging by leveraging representation complexity awareness in a parameter-free manner, providing a more universal and efficient token reduction strategy.

\subsection{Knowledge Distillation}

Knowledge distillation~\cite{kd,ps-kd,at,ab,sp} is a widely adopted technique in deep learning, where a larger model (the ``teacher'') guides the training of a smaller model (the ``student'') by transferring knowledge. By enforcing consistency between teacher and student representations, the student can effectively capture critical information. Originally introduced by Hinton et al.~\cite{kd}, knowledge distillation requires the student to mimic the softened logits of the teacher, thereby injecting ``dark knowledge'' into the student network. Subsequent works explored distillation via intermediate teacher representations~\cite{fitnet} and relational knowledge among features~\cite{rkd}.

Knowledge distillation has also been adapted for vision transformers. DeiT~\cite{touvron2021Deit} introduced a distillation token to transfer label knowledge from the teacher to the student. Manifold Distillation~\cite{hao2021mainfolddistill} constructs fine-grained patch-wise knowledge, enforcing consistency in the manifold space. {DearKD~\cite{chen2022dearkd} proposes a two-stage distillation framework: in the first stage, a CNN teacher distills intermediate features to help the transformer student capture local inductive biases; in the second stage, the student is trained without distillation. CSKD~\cite{zhao2023CSKD} removes pooling before the classifier and treats each spatial feature as an independent input, guided by the CNN’s hard label predictions. ViTKD~\cite{yang2024vitkd} demonstrates that both shallow and deep features of Vision Transformers benefit from separate distillation using mimic and mask generation techniques.}

Inspired by traditional knowledge distillation, we aim for the compressed student to retain information content comparable to the original model. However, conventional distillation methods are not directly applicable to the incomplete representations resulting from token reduction. To address this, we propose a token reconstruction distillation module that restores incomplete features and aligns them with the complete teacher representations. In addition, we design a label distillation strategy tailored to the teacher’s capability, ensuring more efficient and effective consistency constraints between teacher and student models.

\section{Methodology}\label{methodology}

We propose an adaptive token reduction framework for Vision Transformers that balances computational efficiency and information preservation. 

After analyzing the quadratic complexity induced by token interactions, we develop a Collaborative Token Reduction (CTR) module that jointly performs token merging and pruning under an adaptive budget allocation strategy. To compensate for potential structural degradation, a Token Reconstruction Distillation (TRD) module is further introduced to maintain representation fidelity during compression.

\subsection{Preliminaries and Complexity Analysis}

We first revisit the architecture and computational complexity of the Vision Transformer (ViT)~\cite{vit} to clarify the role of token count in inference efficiency.

Given an input image $I \in \mathbb{R}^{3 \times H \times W}$, ViT partitions it into non-overlapping patches of size $P \times P$. Each patch is linearly embedded and concatenated with a learnable class token, yielding
$\mathbf{X} = [\mathbf{X}_{\text{cls}}; \mathbf{X}_1; \cdots; \mathbf{X}_N] + \mathbf{X}_{\text{pos}} 
\in \mathbb{R}^{(N+1) \times d_m},$
where $N = \frac{H W}{P^2}$ denotes the number of image tokens, $d_m$ is the embedding dimension, and $\mathbf{X}_{\text{pos}}$ represents learnable positional embeddings.

With $L$ transformer blocks, the feature propagation is defined recursively as

\begin{equation}
\mathbf{Z}^l =\begin{cases}
\text{Block}^1(\mathbf{X}), & l = 1, \\
\text{Block}^l(\mathbf{Z}^{l-1}), & l > 1.
\end{cases}
\end{equation}

Each transformer block consists of a multi-head self-attention (MHSA) module and a feed-forward network (FFN). For an input $\mathbf{Z}^{l-1}$, the self-attention operation is given by

\begin{equation}
\widehat{\mathbf{Z}}^l =
\text{softmax}\left(
\frac{\mathbf{Q}^l (\mathbf{K}^l)^{\top}}{\sqrt{d_m}}\right)
\mathbf{V}^l \mathbf{W}_{\text{out}}^l,
\end{equation}

where
\[
\mathbf{Q}^l = \mathbf{Z}^{l-1}\mathbf{W}_Q^l,\quad
\mathbf{K}^l = \mathbf{Z}^{l-1}\mathbf{W}_K^l,\quad
\mathbf{V}^l = \mathbf{Z}^{l-1}\mathbf{W}_V^l,
\]
and $\mathbf{W}_Q^l, \mathbf{W}_K^l, \mathbf{W}_V^l, \mathbf{W}_{\text{out}}^l \in \mathbb{R}^{d_m \times d_m}$ are learnable projection matrices.

The subsequent FFN is formulated as

\begin{equation}
\mathbf{Z}^{l}
=
\text{GELU}(\widehat{\mathbf{Z}}^l \mathbf{W}_1 + \mathbf{b}_1)
\mathbf{W}_2 + \mathbf{b}_2,
\end{equation}

where $\mathbf{W}_1 \in \mathbb{R}^{d_m \times d_f}$,
$\mathbf{W}_2 \in \mathbb{R}^{d_f \times d_m}$,
and $d_f$ is typically set to $4d_m$~\cite{dosovitskiy2020image}.

Based on the above formulation, the total floating-point operations (FLOPs) of ViT can be approximated as

\begin{align}
C_{\text{ViT}} 
&= C_{\text{PE}} + L \left( C_{\text{MHSA}} + C_{\text{FFN}} \right) \notag \\
&= 3N d_m 
+ L \left( 4N d_m^2 + 2N^2 d_m + 8N d_m^2 \right).
\label{eqFlops}
\end{align}

The dominant terms consist of the quadratic attention component $2N^2 d_m$ and the linear projection terms proportional to $N d_m^2$. Since the embedding dimension $d_m$ is fixed after model initialization, the overall complexity scales as $O(N^2).$

This quadratic dependency on the token number $N$ indicates that reducing tokens directly alleviates the primary computational bottleneck of ViT, thereby motivating token reduction strategies for efficient inference.

\begin{figure*}[!t]
	\centering
	\includegraphics[width=7in]{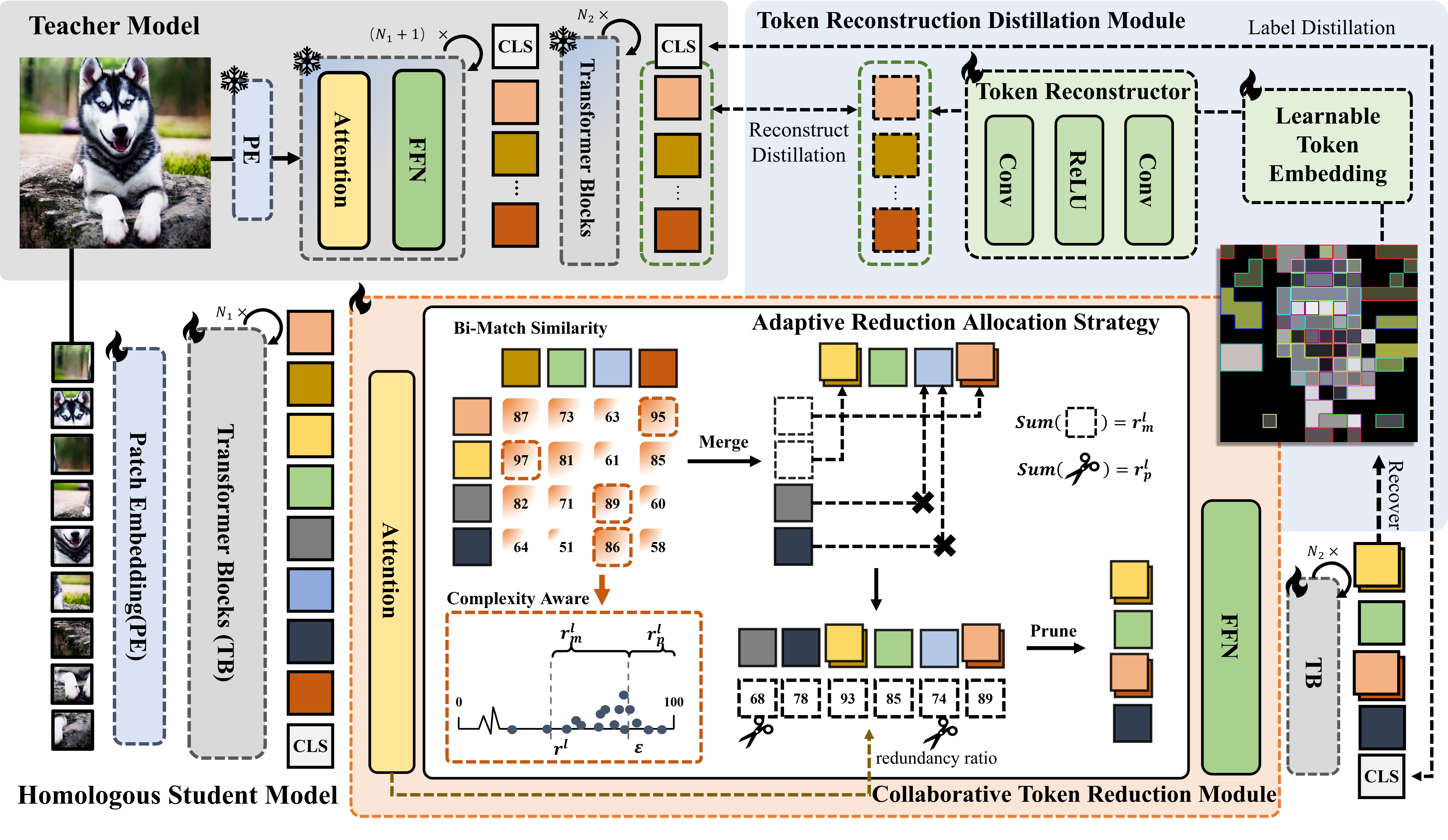}
 \caption{\textcolor{black}{\textbf{Overview of Collaborative Token Reduction with Reconstruction Distillation (CTR\textsuperscript{2}D).} (a) The CTR module is seamlessly embedded into standard transformer blocks, performing joint token merging and pruning without introducing additional trainable parameters. (b) The TRD module constructs a teacher network from the uncompressed model to supervise the compressed student through feature- and label-level distillation. (c) During inference, only the compressed student network is executed, ensuring that the original architectural design and deployment efficiency are fully preserved.}}
	\label{mainFIG}
\end{figure*}

\subsection{Base Collaborative Token Reduction Module}

Although reducing the token count can significantly improve the computational efficiency of Transformers with quadratic complexity, improper token reduction may cause substantial information loss. Token redundancy in vision transformers typically manifests as either highly overlapping tokens or tokens with limited contribution to the final prediction. While token merging and token pruning are individually effective in addressing these redundancies, how to adaptively decide which tokens should be merged and which should be pruned remains a non-trivial problem. To address this challenge, we propose a Collaborative Token Reduction (CTR) module that integrates token merging and pruning in a unified framework to achieve efficient and information-preserving token reduction. 
The overall process is illustrated in the orange region of Figure~\ref{mainFIG}.

We first describe the base version of the proposed CTR module under a fixed token reduction budget.
Given a predefined reduction ratio at each Transformer layer, let the total number of tokens to be removed at the $l$-th block be denoted as $r^l$.
CTR decomposes this budget into two complementary components:
\begin{equation}
r^l = r_m^l + r_p^l,
\end{equation}
where $r_m^l$ and $r_p^l$ denote the numbers of tokens reduced via merging and pruning, respectively.

Under this constraint, CTR performs two coordinated decisions: identifying redundant tokens for merging and selecting low-importance tokens for pruning.
Specifically, to identify tokens suitable for merging, we estimate their pairwise redundancy based on inter-token correlations. Tokens exhibiting high mutual similarity are considered candidates for merging. In parallel, to determine tokens for pruning, we compute token-level importance scores that measure each token’s contribution to the overall representation and prediction. Tokens with consistently low importance are selectively removed.

\subsubsection{\textbf{Token Merging}}
To facilitate structured redundancy estimation, we first construct a bipartite token representation within the proposed CTR module. 
Let the input feature at the $l$-th Transformer block be denoted as 
$\hat{\mathbf{Z}}^l = \{ z_{\text{cls}}^l, z_1^l, \dots, z_N^l \}$, 
where $z_{\text{cls}}^l$ is the class token and $\{z_i^l\}_{i=1}^{N}$ are the visual tokens.

Following the bipartite soft matching paradigm\cite{bolya2022tome}, the visual tokens are partitioned into a source set $\mathcal{S}^l$ and a target set $\mathcal{T}^l$ according to index parity:
\begin{equation}
\mathcal{S}^l = \{ z_{2i - 1}^l \mid i = 1, 2, \dots, \lfloor N / 2 \rfloor \},
\end{equation}
\begin{equation}
\mathcal{T}^l = \{ z_{2j}^l \mid j = 1, 2, \dots, \lfloor N / 2 \rfloor \}.
\end{equation}

To estimate quantify redundancy among visual tokens, we compute pairwise similarities between the source set $\mathcal{S}^l$ and the target set $\mathcal{T}^l$. 
Each token is first projected into the key space using the linear transformation matrix $\mathbf{W}_k^l \in \mathbb{R}^{d \times d}$. 
The similarity between a source token $z_{2i-1}^l \in \mathcal{S}^l$ and a target token $z_{2j}^l \in \mathcal{T}^l$ is defined as the cosine similarity:

\begin{equation}
\mathrm{Sim}_{ij}^l = 
\frac{
\left( z_{2i-1}^l  \mathbf{W}_k^l  \right)^\top 
\left( z_{2j}^l  \mathbf{W}_k^l  \right)
}{
\left\| z_{2i-1}^l  \mathbf{W}_k^l  \right\|
\left\| z_{2j}^l  \mathbf{W}_k^l \right\|
}.
\end{equation}

The resulting similarity matrix 
$\mathrm{Sim}^l \in \mathbb{R}^{|\mathcal{S}^l| \times |\mathcal{T}^l|}$ 
encodes pairwise affinities between tokens in the two sets. 
High similarity values indicate potentially redundant token pairs suitable for merging.

Soft one-to-one correspondences are then established by assigning each source token $z_i^l \in \mathcal{S}^l$ to its most similar target token in $\mathcal{T}^l$:

\begin{equation}
s_i^l = \arg\max_{j \in [1, |\mathcal{T}^l|]} \mathrm{Sim}_{ij}^l, \quad \forall i \in [1, |\mathcal{S}^l|].
\end{equation}

Rather than merging all matched pairs, only the top $r_m^l$ source tokens with the highest similarity scores are selected, ensuring that the number of tokens reduced through merging strictly satisfies the budget constraint. This selective strategy restricts merging to highly redundant token pairs, preventing aggregation of semantically distinct tokens.

For each target token $z_j^l \in \mathcal{T}^l$, we define $M_j^l$ as the set of source tokens assigned to it based on the correspondences $s_i^l$:

\begin{equation}
M_j^l = \{ i \mid s_i^l = j, \; i \in \mathcal{S}^l  \}.
\end{equation}

The merged token representation is then computed as:

\begin{equation}
\tilde{z}_j^l = 
\frac{
z_j^l + \sum\limits_{i \in M_j^l} z_i^l
}{
1 + |M_j^l|
}.
\end{equation}

This operation aggregates semantically similar source tokens into their corresponding target tokens while preserving the dominant representation. 
After merging, the updated token set consists of merged target tokens $\tilde{\mathcal{T}}^l$ and the remaining unmerged source tokens $\tilde{\mathcal{S}}^l$, yielding
$\tilde{\mathbf{Z}}^l = \tilde{\mathcal{S}}^l \cup \tilde{\mathcal{T}}^l$.

\subsubsection{\textbf{Token Pruning}}

After token merging, we further eliminate low-importance tokens by pruning those that contribute minimally to the model output. The merged token set is denoted as $\tilde{\mathbf{Z}}^l = \{\tilde{z}_i^l\}_{i=1}^{N'}$, where $N' = N - r_m^{l}$ represents the number of remaining visual tokens after merging.

Token importance is estimated based on the self-attention distribution. Let the post-merging attention map be $\mathbf{A}^l \in \mathbb{R}^{B \times (N'+1) \times (N'+1)}$, where the first index corresponds to the class token. We measure each token’s importance according to the attention it receives from the class token, modulated by its value magnitude. Let $\mathbf{A}_{\text{cls}}^l = \{ A_{\text{cls};i}^l \}_{i=1}^{N'}$ denote the attention weights from the class token to the visual tokens. The importance score $I_i^l$ for token $\tilde{z}_i^l$ is defined as:
\begin{equation}
I_i^l =\frac{A_{\text{cls};i}^l\cdot \left\|\tilde{z}_i^l \mathbf{W}_v^l\right\|_2}
{\sum_{j=1}^{N'}A_{\text{cls};j}^l\cdot\left\|\tilde{z}_j^l \mathbf{W}_v^l\right\|_2},
\end{equation}
where $\mathbf{W}_v^l$ denotes the value projection matrix in the self-attention module.This formulation approximates the contribution of each token to the final prediction by jointly considering its attention relevance and feature magnitude.


The resulting normalized importance vector is denoted as $\mathbf{I}^l = \{ I_i^l \}_{i=1}^{N'}.$ To satisfy the pruning budget $r_p^l$, we select the indices of the $r_p^l$ tokens with the smallest importance scores:
\begin{equation}
\mathcal{U}^l = \operatorname{TopK}_{\text{smallest}}\left(\mathbf{I}^l,r_p^l\right).
\end{equation}

The pruned token set is therefore given by

\begin{equation}
\hat{\mathbf{Z}}^l =\{\tilde{z}_i^l\mid i \in [1, N'] \setminus \mathcal{U}^l
\}.
\end{equation}

At this stage, both duplicate redundancy and low-contribution redundancy have been removed, yielding a compact yet informative token representation.

By jointly leveraging redundancy estimation and importance evaluation under a fixed reduction budget, the base CTR module establishes a structured mechanism for coordinating token merging and pruning, laying the foundation for the subsequent adaptive allocation strategy.

\subsection{Adaptive Reduction Allocation Strategy for CTR}

While the base CTR module operates under a fixed reduction budget $r^l$, allocating this budget uniformly between merging and pruning across all inputs is suboptimal. 
Due to substantial variations in semantic richness and structural complexity among input samples, a fixed merging–pruning ratio may either over-compress informative tokens or under-utilize redundancy in simpler cases. 
To address this issue, we introduce an adaptive reduction allocation strategy that dynamically determines how the total reduction budget is distributed between merging and pruning for each input instance.

\subsubsection{\textbf{Redundancy Estimation}}

We reuse the similarity scores computed during bipartite token matching to estimate input redundancy. 
For each source token $z_i^l \in \mathcal{S}^l$, its redundancy score is defined as:

\begin{equation}
\rho_i^l =
\max_{j \in [1, |\mathcal{T}^l|]}
\mathrm{Sim}_{ij}^l,
\end{equation}

where larger $\rho_i^l$ indicates stronger similarity to its matched target token and thus higher redundancy.

To quantify the overall redundancy level of the current input, we compute the proportion of source tokens whose redundancy exceeds a threshold $\varepsilon \in (0,1)$:

\begin{equation}
\eta^l =
\frac{1}{|\mathcal{S}^l|}
\sum_{i=1}^{|\mathcal{S}^l|}
\mathbb{I}(\rho_i^l > \varepsilon),
\end{equation}

where $\mathbb{I}(\cdot)$ denotes the indicator function. 
The scalar $\eta^l \in [0,1]$ serves as an input-aware redundancy ratio, reflecting the fraction of highly redundant tokens in the current layer.

\subsubsection{\textbf{Budget Allocation}}

Given a fixed total reduction budget $r^l$ at layer $l$, we allocate the merging and pruning budgets proportionally according to the estimated redundancy ratio:

\begin{equation}
r_m^l = \left\lfloor r^l \cdot \eta^l \right\rfloor,
\qquad
r_p^l = r^l - r_m^l.
\end{equation}

This formulation guarantees that the global constraint 
\(
r_m^l + r_p^l = r^l
\)
is strictly satisfied. 
When the estimated redundancy ratio $\eta^l$ is large, a greater portion of the reduction budget is assigned to merging, since many tokens can be safely aggregated without significant information loss. 
Conversely, when $\eta^l$ is small, the allocation shifts toward pruning, thereby avoiding aggressive merging in structurally complex inputs.

Importantly, all similarity scores $\mathrm{Sim}_{ij}^l$ are already computed during the bipartite matching stage, and the proposed allocation mechanism introduces no additional trainable parameters and negligible computational overhead.

For batch-wise inference, the redundancy ratio $\eta^l$ can be averaged across samples within a batch to maintain consistency in parallel execution.

\subsection{Token Reconstruction Distillation}
Although the proposed CTR module effectively preserves essential information under a constrained token budget, token reduction inevitably introduces partial information loss. To further enhance representation fidelity, we introduce a Token Reconstruction Distillation (TRD) module, where the uncompressed model serves as a teacher to supervise the compressed student model at both feature and label levels. The module is illustrated in the blue region of Figure~\ref{mainFIG}.

Let the final-layer output of the compressed student model be
$\mathbf{Z}_s^L \in \mathbb{R}^{B \times \bar{N} \times d}$,
where $\bar{N}$ denotes the number of retained tokens after reduction.
The corresponding teacher representation is
$\mathbf{Z}_t^L \in \mathbb{R}^{B \times N \times d}$.

To align the token dimensions, we first restore the student tokens to their original spatial positions using the stored index mapping $\mathrm{Idx}$ from the reduction process. The recovered sequence is reshaped back to the original $H \times W$ patch grid:

\begin{equation}\hat{\mathbf{F}}_s^L =\mathrm{Reshape}\big(\mathcal{D}(\mathbf{Z}_s^L, \mathrm{Idx})\big)
\in\mathbb{R}^{B \times d \times H \times W},
\end{equation}

where $\mathcal{D}(\cdot)$ restores retained tokens to their spatial positions, and inspired by MAE \cite{he2022maskedMAE}, the pruned locations are filled with a shared learnable embedding $\kappa \in \mathbb{R}^{d}$.

To enhance spatial coherence, we refine the recovered feature map using a lightweight reconstruction module $\mathrm{Rec}(\cdot)$ consisting of two $3\times3$ convolution layers with ReLU activation:

\begin{equation}
\tilde{\mathbf{F}}_s^L =\mathrm{Rec}(\hat{\mathbf{F}}_s^L).
\end{equation}

The teacher representation is reshaped to the same spatial form
$\mathbf{F}_t^L \in \mathbb{R}^{B \times d \times H \times W}$.
The feature-level distillation loss is then defined as

\begin{equation}
\mathcal{L}_{\text{TRD}}
=\mathrm{MSE}\big(\tilde{\mathbf{F}}_s^L,\mathbf{F}_t^L\big).
\end{equation}

In addition to feature alignment, we further impose label-level supervision to transfer the teacher’s predictive knowledge. Let $q_s$ and $q_t$ denote the logits of the student and teacher networks, respectively. Soft-label distillation is formulated as

\begin{equation}
\mathcal{L}_{\text{soft}}=\tau^2 \cdot\mathrm{KL}\left(\sigma\left(\frac{q_t}{\tau}\right)\|\sigma\left(\frac{q_s}{\tau}\right)\right),
\end{equation}

where $\sigma(\cdot)$ is the softmax function and $\tau$ is the temperature parameter.

We further apply hard-label distillation using the teacher's top-1 prediction:
\begin{equation}
\mathcal{L}_{\text{hard}}=\mathrm{CE}\big(q_s,\operatorname{argmax}(q_t)\big).
\end{equation}

The final training objective is
\begin{equation}
\mathcal{L}=\mathcal{L}_{\text{task}}
+\alpha \mathcal{L}_{\text{TRD}}
+\beta \mathcal{L}_{\text{soft}}
+\gamma \mathcal{L}_{\text{hard}},
\end{equation}

where $\mathcal{L}_{\text{task}}$ denotes the standard task-specific classification loss, and $\alpha$, $\beta$, and $\gamma$ balance feature-level and label-level supervision. 

By reconstructing the compressed representations and enforcing multi-level consistency with the full-capacity teacher model, the proposed TRD module effectively compensates for information loss introduced by token reduction, while introducing no additional computational overhead during inference.

\begin{table}[!t]
\centering
\renewcommand\arraystretch{1.2}
\caption{Comparison with state-of-the-art token reduction methods on multiple vanilla ViT backbones on ImageNet-1K. Models marked with $*$ are trained from scratch for 300 epochs.}
\label{table:performanceOndifferentMethods}
\begin{tabularx}{0.5\textwidth}{>{\centering\arraybackslash}p{0.7cm}>{\centering\arraybackslash}p{2.3cm}>{\centering\arraybackslash}p{1.3cm}>{\centering\arraybackslash}p{1.3cm}>{\centering\arraybackslash}p{1.3cm}}
\hline
\multirow{2}{*}{Model}                     & \multirow{2}{*}{Method}                                & \multirow{2}{*}{Acc. (\%)} & \multirow{2}{*}{Params. (M)} & \multirow{2}{*}{FLOPs (G)} \\ \\ \hline
                          & Baseline                              & 72.20           & 5.6       & 1.3      \\
                          & DynamicViT\cite{rao2021dynamicvit}    & 71.40           & 5.9       & 0.8      \\
                          & Evo-ViT*\cite{xu2022evovit}           & 72.00           & 5.9       & 0.8      \\
                          & EViT\cite{liang2022evit}              & 71.90           & 5.6       & 0.8      \\
                          & ToMe*\cite{bolya2022tome}             & 71.40           & 5.6       & 0.8      \\
                          & PPT\cite{wu2023ppt}                   & 72.10           & 5.6       & 0.8      \\
                          & Diffrate\cite{chen2023diffrate}       & 72.18           & 5.6       & 0.8      \\
                          & PMViT\cite{mao2025pruneandmergePMViT} & 72.00           & 5.6       & 0.8      \\
                          & FATR\cite{lee2025frequencyawaretokenreductionefficient}      & 72.30           & 5.6       & 0.8      \\
                          & TF-ATM\cite{zhang2025tfatm} & 71.60           & 5.6       & 0.8      \\
                          & ATM\cite{lee2025losslesstokenmergingfinetuning} & 72.20           & 5.6       & 0.8      \\
\multirow{-9}{*}{DeiT-T}  & \cellcolor[HTML]{D0CECE}\textbf{Ours} & \cellcolor[HTML]{D0CECE}\textbf{73.30} & \cellcolor[HTML]{D0CECE}\textbf{5.6}  & \cellcolor[HTML]{D0CECE}\textbf{0.8} \\ \hline
                          & Baseline                              & 79.80           & 22.1      & 4.6      \\
                          & DynamicViT\cite{rao2021dynamicvit}    & 79.30           & 22.8      & 3.0      \\
                          & IA-RED²\cite{pan2021IARED}            & 79.10           & -         & 3.2      \\
                          & Evo-ViT*\cite{xu2022evovit}           & 79.40           & 22.4      & 3.0      \\
                          & EViT\cite{liang2022evit}              & 79.50           & 22.1      & 3.0      \\
                          & ATS\cite{fayyaz2022adaptiveATS}        & 79.70           & 22.1      & 2.9      \\
                          & ToMe*\cite{bolya2022tome}             & 79.40           & 22.1      & 2.7      \\
                          & TPS\cite{wei2023jointTPS}             & 79.70           & 22.1      & 3.0      \\
                          & Zero-TPrune\cite{wang2024zeroTprune}  & 79.40           & 22.1      & 3.1      \\
                          & PPT\cite{wu2023ppt}                   & 79.80           & 22.1      & 2.9      \\
                          & Diffrate\cite{chen2023diffrate}       & 79.83           & 22.1      & 2.9      \\
                          & DTEM\cite{lee2024learningDTEM}        & 79.85           & 22.1      & 2.9      \\
                          & PMViT\cite{mao2025pruneandmergePMViT} & 79.80           & 22.1      & 3.0      \\
                          & FATR\cite{lee2025frequencyawaretokenreductionefficient}      & 79.80           & 22.1       & 3.0      \\
                          & TF-ATM\cite{zhang2025tfatm}           & 79.56           & 22.1      & 3.1      \\
                          & ATM\cite{lee2025losslesstokenmergingfinetuning} & 79.92          & 22.1      & 3.0     \\
                          & \cellcolor[HTML]{D0CECE}\textbf{Ours} & \cellcolor[HTML]{D0CECE}\textbf{80.10} & \cellcolor[HTML]{D0CECE}\textbf{22.1} & \cellcolor[HTML]{D0CECE}\textbf{2.9} \\ \cline{2-5} 
                          & PPT                                   & 79.40           & 22.1      & 2.5      \\
                          & Diffrate                              & 79.61           & 22.1      & 2.5      \\
\multirow{-17}{*}{DeiT-S} & \cellcolor[HTML]{D0CECE}\textbf{Ours} & \cellcolor[HTML]{D0CECE}\textbf{79.84} & \cellcolor[HTML]{D0CECE}\textbf{22.1} & \cellcolor[HTML]{D0CECE}\textbf{2.5} \\ \hline
                          & Baseline                              & 81.80           & 86.6      & 17.6     \\
                          & DynamicViT\cite{rao2021dynamicvit}    & 81.30           & 89.4      & 11.5     \\
                          & Evo-ViT*\cite{xu2022evovit}           & 81.30           & 87.3      & 11.7     \\
                          & EViT\cite{liang2022evit}              & 81.30           & 86.6      & 11.6     \\
                          & PPT\cite{wu2023ppt}                   & 81.40           & 86.6      & 11.6     \\
                          & Diffrate\cite{chen2023diffrate}       & 81.59           & 86.6      & 11.5     \\
                          & DTEM\cite{lee2024learningDTEM}        & 81.60           & 86.6      & 11.6     \\
                          & FATR\cite{lee2025frequencyawaretokenreductionefficient}      & 81.80          & 86.6      & 11.6      \\
                          & TF-ATM\cite{zhang2025tfatm}           & 81.05           & 86.6      & 11.5      \\
                          & ATM\cite{lee2025losslesstokenmergingfinetuning} & 81.66          & 86.6      & 11.7     \\
\multirow{-8}{*}{DeiT-B}  & \cellcolor[HTML]{D0CECE}\textbf{Ours} & \cellcolor[HTML]{D0CECE}\textbf{81.74} & \cellcolor[HTML]{D0CECE}\textbf{86.6} & \cellcolor[HTML]{D0CECE}\textbf{11.6} \\ \hline
\end{tabularx}
\end{table}

\section{Experiments}\label{experiments}
In this section, we comprehensively evaluate the proposed CTR\textsuperscript{2}D framework through extensive experiments and ablation studies.

{\bf{Datasets.}}
We conduct experiments on the ImageNet-1K dataset \cite{imagenet}, which contains 1.28 million training images and 50,000 validation images across 1,000 categories. Standard data augmentation is applied during training, including random resized cropping, random horizontal flipping, and normalization. We compare our method with several state-of-the-art token reduction approaches and perform detailed ablation studies to analyze the contribution of each component.

{\bf{Implementation Details.}} 
Experiments are conducted on representative Vision Transformer architectures \cite{touvron2021Deit}, including DeiT-Tiny, DeiT-Small, and DeiT-Base. Following DynamicViT \cite{rao2021dynamicvit}, compression blocks are inserted into the 4\textsuperscript{th}, 7\textsuperscript{th}, and 10\textsuperscript{th} transformer layers, where an equal number $r$ of tokens are removed at each compression stage.

Consistent with EViT \cite{liang2022evit}, we initialize the backbone networks using officially released pre-trained models from the \texttt{timm} library. The uncompressed backbone serves as the teacher in the reconstruction distillation framework, while the compressed network acts as the student model.

The redundancy threshold $\varepsilon$ is set to 0.90, 0.90, and 0.85 for DeiT-Tiny, DeiT-Small, and DeiT-Base, respectively. In the \emph{Finetuned} setting, the entire student model is fine-tuned for 30 epochs, following \cite{liang2022evit}. We adopt the AdamW optimizer \cite{adamw} with a cosine learning rate decay schedule \cite{touvron2021Deit}. The base learning rate is scaled as $\text{batch size}/128 \times 10^{-5}$. The input resolution for both training and evaluation is $224 \times 224$.

All models are trained using PyTorch on 8 NVIDIA RTX 4090 GPUs. Throughput is measured on a single NVIDIA RTX 4090 GPU with a fixed batch size of 256.

\subsection{Main Results}

\textbf{Comparisons with Existing Methods.}
We evaluate the proposed CTR\textsuperscript{2}D framework under varying FLOPs budgets to comprehensively assess its efficiency–accuracy trade-off. The compared token reduction approaches include token pruning methods such as DynamicViT \cite{rao2021dynamicvit}, EViT \cite{liang2022evit}, Evo-ViT \cite{xu2022evovit}, IA-RED\textsuperscript{2} \cite{pan2021IARED}, and ATS \cite{fayyaz2022adaptiveATS}; token merging methods including ToMe \cite{bolya2022tome}, TPS \cite{wei2023jointTPS}, DTEM \cite{lee2024learningDTEM}, FATR\cite{lee2025frequencyawaretokenreductionefficient}, TF-ATM\cite{zhang2025tfatm}, and ATM\cite{lee2025losslesstokenmergingfinetuning}; as well as hybrid strategies that combine pruning and merging, such as PPT \cite{wu2023ppt}, Diffrate \cite{chen2023diffrate}, Zero-TPrune \cite{wang2024zeroTprune}, and PMViT \cite{mao2025pruneandmergePMViT}.

\begin{figure*}[!t]
	\centering
	\includegraphics[width=7in]{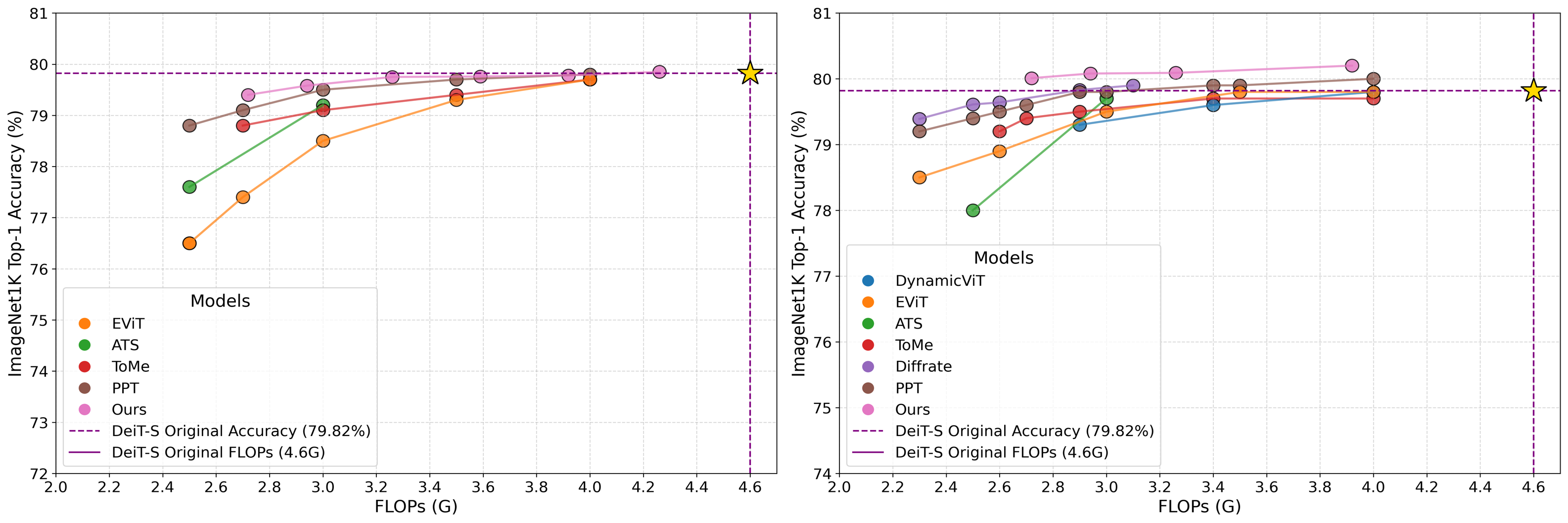}
 \caption{\textcolor{black}{\textbf{Comparison with state-of-the-art methods under different FLOPs budgets.}
Results are shown for both off-the-shelf models (left) and fine-tuned models (right). }}
	\label{FIGPerformanceInDifferentFlops}
\end{figure*}

Notably, unlike methods such as DynamicViT \cite{rao2021dynamicvit}, which introduce additional trainable modules, or approaches like TPS \cite{wei2023jointTPS} and PMViT \cite{mao2025pruneandmergePMViT}, which require specialized or computationally intensive training procedures, our CTR\textsuperscript{2}D framework does not introduce extra trainable components into the backbone architecture. As shown in Table~\ref{table:performanceOndifferentMethods} and Figure~\ref{FIGPerformanceInDifferentFlops}, CTR\textsuperscript{2}D consistently achieves superior or highly competitive accuracy under comparable computational budgets.

Specifically, on DeiT-Tiny, CTR\textsuperscript{2}D reduces FLOPs by 38.5\% while improving Top-1 accuracy by +1.06\% over the baseline, reaching 73.30\%. 
For DeiT-Small, we evaluate two compression settings with FLOPs of 2.9G and 2.5G. At 2.9G FLOPs, CTR\textsuperscript{2}D achieves a 37\% reduction in computation while improving accuracy by +0.30\% compared to the baseline. Even at a more aggressive compression level of 2.5G FLOPs, CTR\textsuperscript{2}D still outperforms several competing methods operating at 2.9G FLOPs, attaining a Top-1 accuracy of 79.84\%.
On DeiT-Base, CTR\textsuperscript{2}D maintains almost no performance degradation under substantial compression. After reducing FLOPs by 34.1\%, the Top-1 accuracy decreases by only 0.03\%, achieving 81.74\%. This result demonstrates that CTR\textsuperscript{2}D effectively preserves semantic integrity even under significant token reduction.

\begin{figure}[t]
	\centering
	\includegraphics[width={0.5\textwidth}]{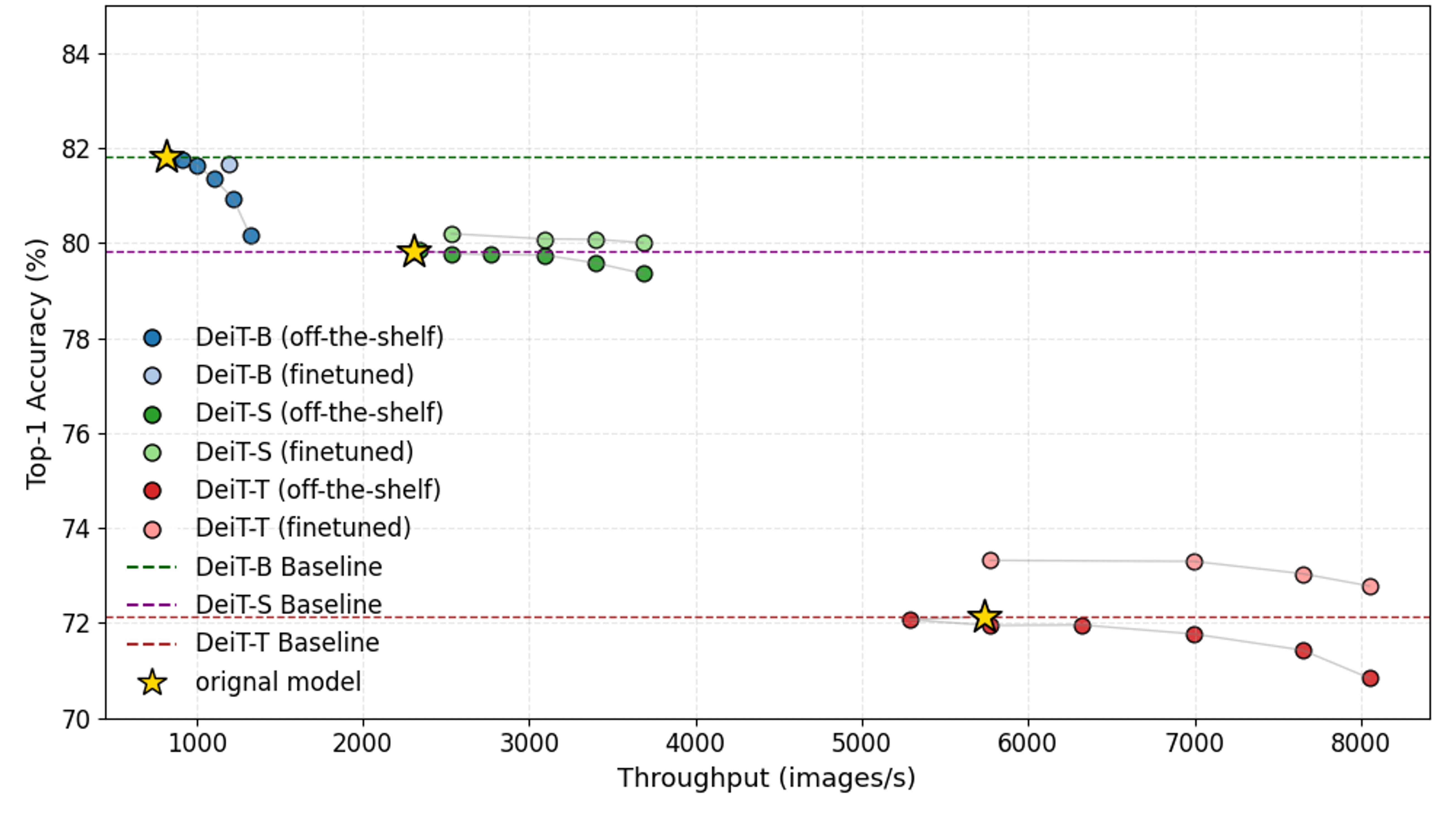}
	\caption{\textcolor{black}{\textbf{Throughput evaluation across different ViT scales.} Inference throughput is measured for both off-the-shelf and fine-tuned models to assess practical deployment efficiency.}}
	\label{fig:performanceInselfMethod}
\end{figure}

\textbf{Comparisons with Off-the-Shelf and Fine-Tuned Performance under Various FLOPs.}
A key advantage of CTR\textsuperscript{2}D is that it does not introduce additional trainable modules into the backbone architecture, allowing it to achieve competitive performance even in an off-the-shelf setting without further retraining. 
We take DeiT-Small as the baseline model and compare it with representative token reduction methods under varying FLOPs budgets, as shown in the left panel of Figure~\ref{FIGPerformanceInDifferentFlops}. The corresponding fine-tuned results are reported in the right panel.

In the off-the-shelf setting, CTR\textsuperscript{2}D consistently maintains strong competitiveness across different FLOPs levels, particularly under aggressive compression ratios where performance degradation is more pronounced for other methods. This indicates that the proposed collaborative reduction mechanism preserves structural information more effectively before any task-specific adaptation.
After fine-tuning, the performance advantage becomes more evident. CTR\textsuperscript{2}D achieves superior accuracy–efficiency trade-offs across the evaluated FLOPs range. Notably, even when compressed to 2.72G FLOPs, our method surpasses the original DeiT-Small baseline operating at 4.6G FLOPs, demonstrating that adaptive token allocation combined with reconstruction distillation can compensate for substantial computational reduction.

\textbf{Comparisons under Different Throughput Budgets.}
Beyond FLOPs, throughput is a critical metric for evaluating practical deployment efficiency. We therefore measure inference throughput for both off-the-shelf and fine-tuned models across different ViT scales.

The results in Figure~\ref{fig:performanceInselfMethod} show that CTR\textsuperscript{2}D consistently improves throughput while preserving, or even improving, classification accuracy. After fine-tuning, our method surpasses the original baseline performance on both DeiT-Small and DeiT-Tiny. Specifically, DeiT-Small achieves a $1.6\times$ speedup with a +0.21\% gain in Top-1 accuracy, while DeiT-Tiny obtains a $1.4\times$ acceleration accompanied by a +0.64\% improvement. These results confirm that the proposed collaborative reduction strategy enhances computational efficiency without sacrificing semantic integrity, and that the reconstruction distillation module further stabilizes compressed representations.

\begin{figure}[!t]
	\centering
	\includegraphics[width=3.5in]{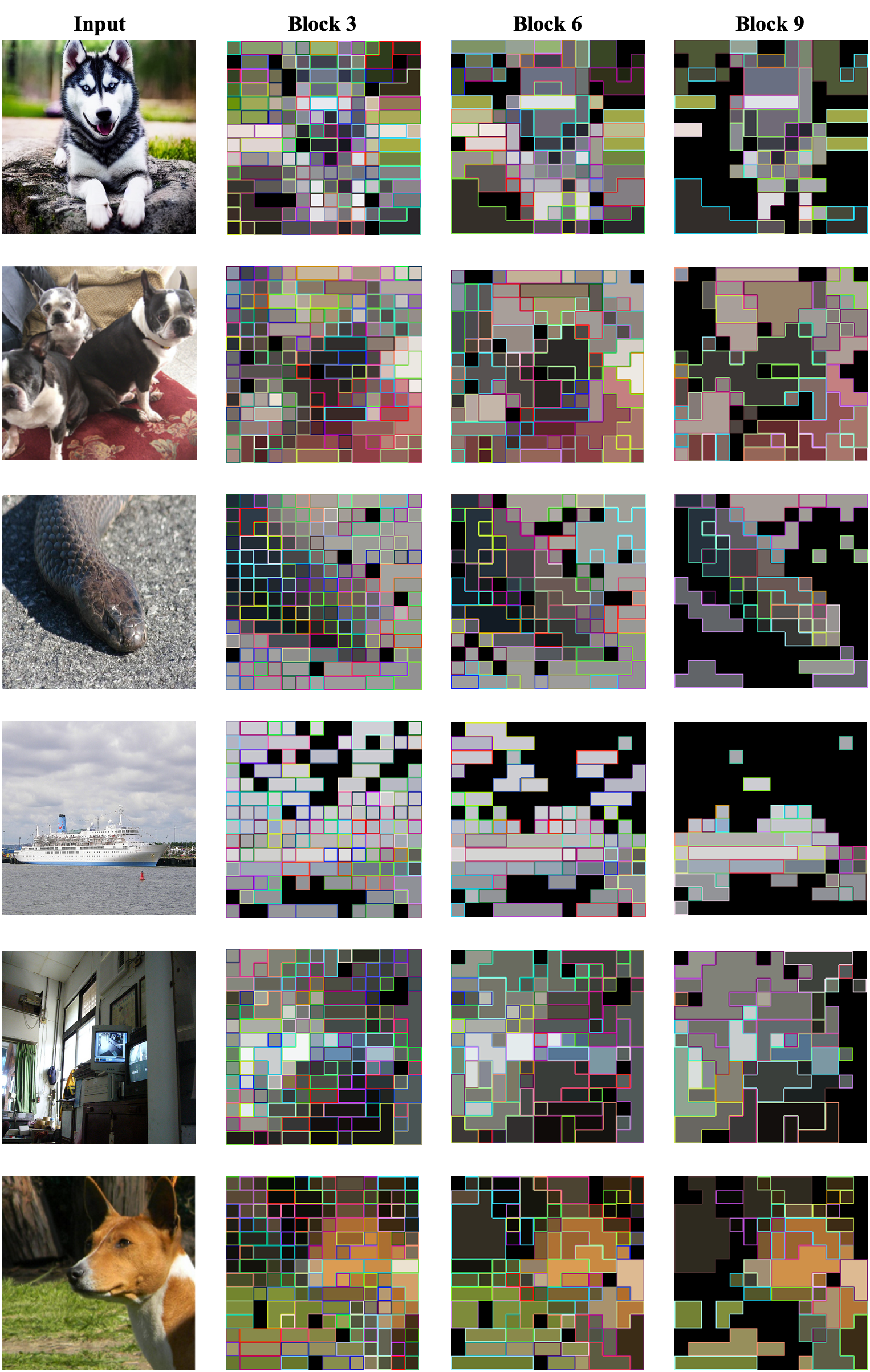}
	\caption{\textbf{Visualization of CTR\textsuperscript{2}D on ImageNet-1K.} 
Masked regions indicate low-importance redundancies that are pruned, while patches with matching inner and border colors denote duplicated tokens that are merged.
    }
	\label{fig:VisBlock}
\end{figure}

\textbf{Visualization of Token Reduction Results.}
To further analyze the behavior of CTR\textsuperscript{2}D, we visualize the intermediate token reduction process at different compression blocks, as illustrated in Fig.~\ref{fig:VisBlock}. The results reveal that the model dynamically adjusts the proportion of pruning and merging across layers according to the input representation complexity.

As the network depth increases, redundant and low-importance tokens are progressively removed, while informative tokens remain preserved. The final-stage visualizations show that the compressed model focuses more strongly on semantically relevant regions corresponding to the primary object, while retaining a limited yet diverse set of contextual tokens that contribute to classification.
Moreover, the adaptive allocation mechanism exhibits input-dependent behavior: complex scenes tend to trigger a higher proportion of merging to maintain information diversity, whereas structurally simpler inputs permit more aggressive pruning. This observation aligns with the design principle of our adaptive reduction strategy and provides qualitative evidence that CTR\textsuperscript{2}D achieves complexity-aware token compression.

Overall, these visual analyses not only support the quantitative results but also demonstrate that CTR\textsuperscript{2}D improves both efficiency and interpretability through structured collaborative token reduction.

\subsection{Ablation Studies}
We conduct extensive ablation studies to analyze the effectiveness of each component in the proposed framework.

\textbf{Impact of the Distillation Module on Model Accuracy.}
To evaluate the effectiveness of the proposed Token Reconstruction Distillation (TRD) module, we perform ablation experiments on the DeiT-Small model. Table~\ref{table::distillAblation} reports the Top-1 accuracy on the ImageNet1K validation set under different combinations of loss components.
In the table, $\Delta$ denotes the accuracy improvement relative to the baseline configuration trained using only the classification loss. The parameter $r$ represents the number of tokens removed at each compression layer.

From Table~\ref{table::distillAblation}, we observe that introducing the label distillation strategy consistently improves model performance across all configurations. Specifically, when the token removal numbers are 76 and 50, the DeiT-Small model achieves accuracy gains of +0.32\% and +0.14\%, respectively.
When the token reconstruction distillation component is further incorporated, the improvement becomes slightly more pronounced. Although the additional gains in the DeiT-Small/76 and DeiT-Small/50 settings are relatively modest, an extra +0.10\% improvement is observed when reconstruction distillation is combined with label distillation.
These results suggest that the feature-level reconstruction supervision and the label-level distillation signals provide complementary guidance during training. Overall, the ablation study confirms that each loss component within the TRD framework contributes positively to improving model accuracy under token compression.

\begin{table}[!t]
\centering
\caption{Ablation study of different distillation configurations on DeiT-Small.}
\label{table::distillAblation}
\renewcommand\arraystretch{1.2}
\begin{tabularx}{0.5\textwidth}{>{\centering\arraybackslash}X>{\centering\arraybackslash}X>{\centering\arraybackslash}X>{\centering\arraybackslash}X>{\centering\arraybackslash}X>{\centering\arraybackslash}p{2cm}>{\centering\arraybackslash}X}
\hline
Model                       & r                   & CE & LB & TRD & Top-1 Acc.\% & $\Delta$ \\ \hline
\multirow{8}{*}{DeiT-S} & \multirow{4}{*}{76} & \checkmark  &                    &                                & 79.42          & -      \\
                            &                     & \checkmark  & \checkmark                  &                                & 79.74          & +0.32  \\
                            &                     & \checkmark  &                    & \checkmark                              & 79.53          & +0.11  \\
                            &                     & \checkmark  & \checkmark                  & \checkmark                              & 79.84          & +0.42  \\ \cline{2-7} 
                            & \multirow{4}{*}{50} & \checkmark  &                    &                                & 79.85          & -      \\
                            &                     & \checkmark  & \checkmark                  &                                & 79.99          & +0.14  \\
                            &                     & \checkmark  &                    & \checkmark                              & 79.80          & -0.05  \\
                            &                     & \checkmark  & \checkmark                  & \checkmark                              & 80.10          & +0.25  \\ \hline
\end{tabularx}
\end{table}

\begin{table*}[t!]
\centering
\caption{Comparison of different token reduction assignment policies.}
\label{table::PolicyAblation}
\renewcommand\arraystretch{1.2} 
\begin{tabularx}{1\textwidth}{>{\centering\arraybackslash}p{1.3cm}>{\centering\arraybackslash}X|>{\centering\arraybackslash}p{1.3cm}>{\centering\arraybackslash}p{1.3cm}>{\centering\arraybackslash}p{1.3cm}>{\centering\arraybackslash}p{1.3cm}>{\centering\arraybackslash}p{1.3cm}|>{\centering\arraybackslash}p{1.5cm}>{\centering\arraybackslash}p{1.5cm}>{\centering\arraybackslash}p{1.5cm}}
\cline{1-10}
\multirow{2}{*}{Model} & \multirow{2}{*}{r} & \multicolumn{8}{c}{Token Reduction Assignment Policy} \\ \cline{3-10}
                       &                   & Random & PP     & MP & PM & MM     & Ours & Reversion A & Reversion B \\ \cline{1-10}
DeiT-B                 & 47                & 80.86  & 80.58 & \ul{81.07} & 81.02 & 80.24 & \textbf{81.15} & 80.64 & 81.02 \\
DeiT-B                 & 76                & 78.40  & 77.50 & 78.87 & \ul{79.19} & 75.34 & \textbf{79.46} & 77.64 & 78.35 \\
DeiT-S                 & 50                & 79.36  & 78.37 & 79.38 & 79.45 & 79.38 & \textbf{79.58} & \ul{79.46} & 79.14 \\
DeiT-S                 & 76                & 78.44  & 75.80 & \ul{78.82} & 78.74 & 78.37 & \textbf{78.95} & 78.43 & 77.40 \\
DeiT-T                 & 45                & 71.23  & 69.61 & 71.48 & 71.51 & 71.59 & \textbf{71.67} & \ul{71.64} & 70.81 \\
DeiT-T                 & 60                & 70.20  & 66.48 & 70.26 & 70.58 & 70.27 & \textbf{70.77} & \ul{70.72} & 68.64 \\ \cline{1-10}
\end{tabularx}
\end{table*}

\textbf{Different Token Reduction Assignment Policies.}
To further validate the necessity of the proposed reduction assignment strategy, we conduct additional experiments under the off-the-shelf setting to compare our approach with several alternative policies, including a random policy, rule-based policies, and inversion policies.

The rule-based policies include two extreme configurations that rely entirely on a single redundancy removal strategy. Specifically, ``MP'' denotes the merge-then-prune policy, while ``PM'' represents the prune-then-merge policy. In addition, we design two inversion policies to contrast with our proposed strategy. In these settings, ``A'' refers to reversing the order of merge and prune operations, whereas ``B'' denotes reversing the number of tokens allocated to each operation.

The experimental results are summarized in Table~\ref{table::PolicyAblation}. In the table, bold numbers indicate the best-performing strategy under each configuration, while underlined numbers represent the second-best results. All experiments are conducted on a single NVIDIA RTX 4090 GPU with a batch size of 32.

From Table~\ref{table::PolicyAblation}, we observe that different backbone models exhibit varying preferences for the two redundancy removal strategies. For example, the DeiT-Base model performs better under the full-pruning configuration, clearly outperforming the full-merging counterpart. In contrast, DeiT-Small and DeiT-Tiny achieve stronger off-the-shelf performance under the full-merging configuration. Despite these differences, the proposed representation-aware allocation strategy consistently achieves the best performance across all configurations, yielding an average improvement of 0.51\% over the random policy.

Further analysis of the extreme policies, namely full-pruning (``PP'') and full-merging (``MM''), shows that neither strategy can consistently achieve the best or second-best performance compared with approaches that jointly consider both redundancy reduction mechanisms. This observation highlights the advantage of combining pruning and merging within a unified framework.

Moreover, the strategy inversion experiments provide additional insights into the effectiveness of the proposed allocation scheme. Reversing the operation order (Strategy A), which applies pruning before merging, leads to noticeably worse results than the merge-first strategy adopted in our method. Similarly, reversing the token allocation (Strategy B) also degrades performance. These results further demonstrate the effectiveness of the proposed adaptive reduction assignment policy in balancing different redundancy removal operations.

\begin{table}[!t]
\centering
\caption{Sensitivity analysis of the redundancy threshold $\varepsilon$. 
Models marked with $*$ are fine-tuned.}
\label{table::thresholdAblation}
\renewcommand\arraystretch{1.2} 
\begin{tabular}{cccccccc}
\hline
Model                       & r                   & \multicolumn{5}{c}{Redundancy Threshold $\varepsilon$}                     & $\Delta$              \\ \hline
\multirow{4}{*}{DeiT-Small} & \multirow{2}{*}{50} & 0.88  & 0.89  & \textbf{0.90}  & 0.91           & 0.92  & \multirow{2}{*}{0.10} \\
                            &                     & 79.49 & 79.58 & \textbf{79.58} & 79.57          & 79.51 &                       \\ \cline{2-8} 
                            & \multirow{2}{*}{76} & 0.88  & 0.89  & \textbf{0.90}  & 0.91           & 0.92  & \multirow{2}{*}{0.20} \\
                            &                     & 78.81 & 78.89 & \textbf{78.95} & 78.83          & 78.75 &                       \\ \hline
\multirow{4}{*}{DeiT-Base}  & \multirow{2}{*}{47} & 0.79  & 0.80  & 0.81           & \textbf{0.82}  & 0.83  & \multirow{2}{*}{0.17} \\
                            &                     & 80.98 & 81.12 & 81.04          & \textbf{81.15} & 81.06 &                       \\ \cline{2-8} 
                            & \multirow{2}{*}{76} & 0.80  & 0.79  & \textbf{0.78}  & 0.77           & 0.76  & \multirow{2}{*}{0.17} \\
                            &                     & 79.29 & 79.43 & \textbf{79.46} & 79.45          & 79.42 &                       \\ \hline
\multirow{2}{*}{DeiT-Base*} & \multirow{2}{*}{47} & 0.80  & 0.82  & \textbf{0.84}  & \textbf{0.86}  & 0.88  & \multirow{2}{*}{0.09} \\
                            &                     & 81.58 & 81.62 & \textbf{81.67} & \textbf{81.67} & 81.63 &                       \\ \hline
\end{tabular}
\end{table}

\begin{table}[!t]
\centering
\begin{minipage}[t]{0.23\textwidth}
\centering
\caption{Impact of batch size selection.}
\label{table::batchsizeselection}
\renewcommand\arraystretch{1.2}
\begin{tabularx}{\textwidth}{>{\centering\arraybackslash}X>{\centering\arraybackslash}X>{\centering\arraybackslash}X}
\hline
Batchsize & S/50 & S/76 \\ \hline
8         & 79.5 & 78.88 \\ 
16        & 79.56 & 78.83 \\ 
32        & \textbf{79.59} & \textbf{78.95} \\ 
64        & 79.55 & 78.8 \\ \hline
\end{tabularx}
\end{minipage}
\hfill
\begin{minipage}[t]{0.23\textwidth}
\centering
\caption{Impact of the mixup ratio (MR).}
\label{table::MIXUPRATIO}
\renewcommand\arraystretch{1.2}
\begin{tabularx}{\textwidth}{>{\centering\arraybackslash}X>{\centering\arraybackslash}X>{\centering\arraybackslash}X}
\hline
MR & S/76 & B/47 \\ \hline
0.0   & \textbf{79.84} & 81.51 \\ 
0.2   & 79.63 & 81.62 \\ 
0.4   & 79.56 & 81.61 \\ 
0.6   & 79.50 & 81.64 \\ 
0.8   & 79.43 & \textbf{81.74} \\ \hline
\end{tabularx}
\end{minipage}
\hfill
\begin{minipage}[t]{0.23\textwidth}
\centering
\caption{Impact of reconstruction module design.}
\label{table::reconstructionselection}
\renewcommand\arraystretch{1.2}
\begin{tabularx}{\textwidth}{>{\centering\arraybackslash}X>{\centering\arraybackslash}X}
\hline
RM & S/76 \\ \hline
Baseline & 79.74 \\ 
+Linear & 79.76 \\ 
+Conv3 & \textbf{79.84} \\ 
+Decoder & 79.81 \\ \hline
\end{tabularx}
\end{minipage}
\hfill
\begin{minipage}[t]{0.23\textwidth}
\centering
\caption{Impact of the label distillation (LD) mode.}
\label{table::LABELDISTILLMODE}
\renewcommand\arraystretch{1.2}
\begin{tabularx}{\textwidth}{>{\centering\arraybackslash}X>{\centering\arraybackslash}X>{\centering\arraybackslash}X>{\centering\arraybackslash}X}
\hline
LD       & T/40           & S/76 & B/47          \\ \hline
Baseline & \textbf{73.18} & 79.48 & 81.39         \\ 
Soft     & \textbf{73.30} & 79.79 & 81.30         \\ 
Hard     & 73.16          & \textbf{79.84} & \textbf{81.74} \\ \hline
\end{tabularx}
\end{minipage}

\end{table}

\textbf{Impact of redundancy threshold.}
As a key hyperparameter in CTR\textsuperscript{2}D, the redundancy threshold $\varepsilon$ determines the number of tokens removed in each redundancy compression operation. To evaluate the sensitivity of the proposed method to this parameter, we conducted experiments using multiple model variants and different token removal settings $r$. The results are reported in Table~\ref{table::thresholdAblation}.
We evaluate five threshold values around the empirically optimal setting. The results show that under the \emph{off-the-shelf} setting, the accuracy variation across these values remains within 0.1\%--0.2\% for all tested models. After fine-tuning, the variation further decreases to approximately 0.09\%.
These observations indicate that the proposed redundancy threshold is not highly sensitive to precise tuning. In practice, the method maintains stable performance across a reasonable range of threshold values, demonstrating strong robustness under different model configurations and token removal settings.

\textbf{Impact of batch size selection.}
To preserve computational parallelism during inference, CTR\textsuperscript{2}D computes token removal indicators at the sample level and then averages these indicators within each batch to obtain the final removal decision for each sample. This design allows token compression to be performed while maintaining efficient batch processing.
To investigate whether this design introduces sensitivity to batch size, we conducted a parametric study over different batch sizes. The results are summarized in Table~\ref{table::batchsizeselection}.
For the DeiT-Small model under two token removal configurations, the Top-1 accuracy variation remains very small when the batch size increases from 8 to 64, with fluctuations only between 0.09\% and 0.10\%.
These results suggest that the batch-wise averaging strategy effectively reconciles the potential conflict between sample-level redundancy estimation and batch-level computational parallelism, while introducing negligible impact on model accuracy.

\textbf{Impact of mixup ratio.}
The proposed Token Reconstruction Distillation modifies the mixup strength during the fine-tuning stage to reduce the optimization difficulty for compressed student models. To study the influence of this design, we evaluate different mixup ratios on models of different scales, with results summarized in Table~\ref{table::MIXUPRATIO}.
For the DeiT-Small/76 configuration, model performance consistently improves as the mixup strength decreases, indicating that weaker data mixing helps stabilize the optimization of smaller compressed models. In contrast, for the DeiT-Base/47 configuration, the performance reaches its lowest point when the mixup ratio is set to 0.0, and slightly improves as the mixup strength increases.
These observations suggest that the optimal mixup strategy depends on model capacity. For relatively small compressed models, reducing mixup strength can simplify the training objective and improve learning efficiency. For larger models with stronger representation capacity, moderate mixup can still provide beneficial regularization effects.

\textbf{Impact of reconstruction module selection.}
We further investigate the influence of different reconstruction modules used in the token reconstruction distillation framework. Specifically, we evaluate three types of reconstruction modules: linear-based, convolution-based, and decoder-based modules. The experimental results are shown in Table~\ref{table::reconstructionselection}.
All experiments are conducted using the DeiT-Small/76 configuration. The mixup ratio is set to 0.0 and the hard label distillation coefficient is fixed at 0.5 to establish a consistent baseline.
The results show that all three reconstruction modules lead to performance improvements compared with the baseline model without reconstruction. Among them, the convolution-based reconstruction module achieves the best performance, providing a 0.10\% accuracy gain over the baseline.
This result suggests that convolution-based reconstruction is more effective at recovering spatially structured token information, thereby facilitating more informative feature distillation between teacher and student models. Based on this observation, we adopt the convolutional module as the default reconstruction module in CTR\textsuperscript{2}D.

\textbf{Impact of label distillation mode.}
The effectiveness of label distillation largely depends on the capability of the teacher model and the capacity of the student model. To study the impact of different distillation strategies, we evaluate both hard label distillation and soft label distillation on DeiT models of different sizes. The results are reported in Table~\ref{table::LABELDISTILLMODE}.
For the DeiT-Small and DeiT-Base models, hard label distillation consistently improves model performance. In particular, the DeiT-Base model achieves a performance gain of +0.35\% compared to the soft label distillation setting. This suggests that when the student model has sufficient capacity, hard labels can provide clearer supervision signals.
However, for the smaller DeiT-Tiny model, hard label distillation leads to a performance drop of -0.41\%, while soft label distillation yields a modest improvement of +0.04\%. This indicates that softer probability distributions from the teacher can provide more informative guidance for low-capacity student models.
Based on these observations, we adopt soft label distillation for the Tiny model and hard label distillation for the Small and Base models in our experiments.

\section{Conclusion}\label{conclusion}

In this paper, we propose CTR\textsuperscript{2}D, an efficient token reduction framework for vision transformers. The proposed collaborative token reduction strategy jointly integrates token pruning and token merging within a unified transformer block and dynamically allocates the reduction budget according to the complexity of the input representation, enabling effective removal of both duplicated and low-importance redundancies while mitigating information loss.

To further preserve informative representations, we introduce a reconstruction distillation mechanism in which the uncompressed model guides the compressed student network through both prediction alignment and feature reconstruction. Notably, our method does not introduce additional trainable parameters, allowing strong off-the-shelf performance.

Extensive experiments across multiple model scales and computational budgets demonstrate that CTR\textsuperscript{2}D consistently improves efficiency while maintaining or even enhancing model accuracy. We hope this work provides useful insights for the design of efficient vision transformers.

\bibliographystyle{IEEEtran}
\bibliography{reference}

\newpage

\vfill

\end{document}